\documentclass[]{kingsoft}

\floatname{algorithm}{Algorithm}
\newcolumntype{Y}{>{\raggedright\arraybackslash}X}

\title{CardKS: Residual Key-Structure Modeling\\for Long-Horizon Decisions}

\author[1,3,*]{Zhenxin Lin}
\author[1,*]{Zhouzheng Xu}
\author[4]{Yuchen Zou}
\author[2]{Wenhao Chen}
\author[2]{Jianyu Chen}
\author[1]{Anzheng Wang}
\author[1]{Yonggao Tang}
\author[5]{Hao Huang}
\author[3]{Yun Rui}
\author[1,\dagger]{Kai Chen}
\author[1]{Haibiao Chen}

\affiliation[1]{AI Product Center, Kingsoft Corporation}
\affiliation[2]{Seayoo, Kingsoft Corporation}
\affiliation[3]{School of Information and Electronic Engineering, East China Normal University}
\affiliation[4]{Academy of Advanced Interdisciplinary Studies, Wuhan University}
\affiliation[5]{School of Integrated Circuits, Harbin Institute of Technology, Shenzhen}

\contribution[*]{Equal contribution}
\contribution[\dagger]{Corresponding author}

\abstract{%
Imperfect-information games require agents to make long-horizon decisions under partial observability and large, structured action spaces. In combinatorial card games, each action not only determines the immediate play but also reorganizes the remaining resources into different playable combinations. Existing methods commonly rely on learned return-based value models to score legal actions or filter candidate sets. However, learning reliable rankings from sparse, delayed rewards demands extensive self-play, and estimation bias can prematurely exclude structure-preserving actions before the downstream policy can explore them. To address this challenge, we propose CardKS, a residual-structure modeling framework for card games with large combinatorial action spaces. For each legal action, CardKS computes the directly induced residual hand and performs a bounded depth-first search with optimistic upper-bound pruning over its feasible arrangements---disjoint complete covers by legal combinations. A linear structural-value function jointly evaluates remaining group burden, preserved combination assets, and context-dependent control potential, with coefficients calibrated from human-expert decisions to retrieve a compact Top-$K$ candidate support. A candidate-conditioned Actor--Critic then encodes the information state, candidate actions, and explicit residual-structure summaries to learn long-horizon decisions via online PPO self-play. We also construct KSCB, a de-identified human-expert benchmark for GuanDan and DouDizhu, and develop KSPlay for high-throughput rule simulation and parallel evaluation. Extensive experiments across GuanDan, DouDizhu, and Gin Rummy---including equal-budget retrained structural ablations and Top-$K$ sensitivity analyses---demonstrate consistent gains over domain-specialized baselines.%
}

\correspondence{\email{zhenxinlin290@gmail.com}, \email{xuzhouzheng@kingsoft.com}, \email{chenkai5@kingsoft.com}}
\checkdata[CardKS Repository]{\url{https://github.com/Calix-L/CardKS}}
\checkdata[DanKS Repository]{\url{https://github.com/Calix-L/DanKS}}
\checkdata[Online Demo]{\url{https://calixlin.com/CardKS/}}

\begin{document}

\maketitle

\section{Introduction}
\label{sec:introduction-zh}

Complex games have long served as important testbeds for evaluating artificial intelligence in reasoning, planning, and sequential decision-making. Deep reinforcement learning has enabled game-playing agents to achieve remarkable success in perfect-information games, including Go~\citep{alphago}, checkers~\citep{checkers}, and chess~\citep{alphazero}. However, imperfect-information games require reasoning under uncertainty over hidden states. GuanDan and DouDizhu further introduce competitive and cooperative interactions, where agents must infer teammates' intentions and opponents' states through gameplay. Addressing hidden information, team interactions, and the trade-off between immediate decisions and long-term hand structure remains a substantial challenge for agent design.

Prior work addresses this challenge through hidden-information reasoning and combinatorial action modeling. DeltaDou performs information-set search over inferred opponent hands~\citep{deltadou}, while PerfectDou uses complete training states to improve value estimation and credit assignment~\citep{perfectdou}. For combinatorial decisions, CQN selects a hand decomposition before choosing an action~\citep{you2020combinatorial}; DouZero and DanZero apply deep Monte Carlo networks to evaluate legal actions~\citep{douzero,danzero}; and DanZero+ filters candidates with a pretrained model before learning candidate-level selection through PPO~\citep{danzeroplus}. These methods advance hidden-state reasoning and policy learning over large action spaces.

However, most existing methods rely on learned value models to handle combinatorial actions, either by directly scoring legal actions or by selecting a smaller candidate set. Learning reliable rankings from sparse and delayed rewards requires extensive self-play and substantial training cost, and may converge to suboptimal estimates. More importantly, candidate selection inherits this estimation bias. Once a potentially valuable action is excluded, the online policy cannot explore it or recover its long-term value through self-play. This motivates a candidate construction mechanism that explicitly preserves future action structures rather than relying solely on learned values.

To overcome these limitations, we propose CardKS, a transferable structured decision framework for card games with large combinatorial action spaces. CardKS couples structural value--guided candidate retrieval with candidate-conditioned policy learning. Rather than inferring hidden states during candidate filtering, the retrieval module evaluates how each legal action reorganizes the acting player's visible remaining resources via bounded arrangement search and a human-calibrated linear structural-value function, constructing a compact Top-$K$ candidate support. The policy module jointly encodes the observable information state, candidate actions, and residual-structure summaries, learning long-horizon strategic trade-offs---such as initiative control, bomb conservation, and teammate coordination---through online PPO self-play.

Our main contributions are summarized as follows:
\begin{itemize}
  \item We propose CardKS, which integrates residual\hyp{}hand\hyp{}structure\hyp{}aware candidate retrieval with candidate\hyp{}conditioned Actor--Critic learning. Across GuanDan, DouDizhu, and Gin Rummy, CardKS achieves state-of-the-art performance while maintaining high expert-action coverage and low-latency decision-making.

  \item We construct and release KS Card Benchmark (KSCB), the first expert-level dataset covering both GuanDan and DouDizhu. KSCB contains nearly 1,000 curated expert games per game and more than 100,000 annotated decision points, enabling imitation learning, offline reinforcement learning, and policy evaluation in imperfect-information card games.

  \item We design and implement KSPlay, a scalable platform supporting rules-as-code execution, massively parallel simulation, distributed policy evaluation, high-throughput self-play, and online inference. KSPlay consistently improves simulation throughput over existing open-source environments, achieving up to $2.10\times$ speedup while supporting low-millisecond end-to-end decisions.
\end{itemize}

\section{Related Work}
\label{sec:related-work-zh}

Imperfect-information games require agents to reason under hidden states while handling competition, cooperation, and long-horizon credit assignment. Existing work can be organized into two main directions: game-theoretic solving and self-play learning under partial observability, and scalable decision-making over large, state-dependent combinatorial action spaces. We review these two directions below.

\subsection{Imperfect-Information Game Solving and Self-Play Learning}
\label{sec:related-solving-zh}

CFR minimizes counterfactual regret over information sets, providing a classical framework for two-player zero-sum imperfect-information games~\citep{zinkevich2007cfr}; Deep CFR replaces tabular regrets with neural approximators~\citep{brown2019deepcfr}. In poker, DeepStack uses learned value functions for continual re-solving, Libratus combines blueprint strategies with subgame solving, and ReBeL integrates reinforcement learning with public-belief search~\citep{moravcik2017deepstack,brown2018libratus,brown2020rebel}.

At larger scales, NFSP combines fictitious play with deep reinforcement learning, while Suphx applies distributed self-play to four-player Mahjong~\citep{heinrich2016nfsp,li2020suphx}. DouZero and DanZero use deep Monte Carlo value estimation in DouDizhu and GuanDan, respectively, and PerfectDou incorporates privileged information during training~\citep{douzero,danzero,perfectdou}. Unlike methods that optimize search, values, or policies over game-defined actions, CardKS constructs compact state-dependent candidate spaces by explicitly modeling post-action residual structures.

\subsection{Large-Scale Combinatorial Action Modeling}
\label{sec:related-actions-zh}

Large, state-dependent action spaces complicate exploration and value estimation. Wolpertinger retrieves discrete candidates through continuous embeddings~\citep{dulacarnold2015largeaction}, Action Branching factorizes joint actions~\citep{tavakoli2018actionbranching}, and action representation learning captures latent action relationships~\citep{chandak2019actionrepr}. Language-model agents have also been studied for intention inference in GuanDan~\citep{yim2024guandan} and for prompting, task-specific fine-tuning, and multitask transfer across card games~\citep{llm4card}. RLCard offers reinforcement-learning environments and baseline agents for card games~\citep{rlcard}. These methods reduce complexity through retrieval, factorization, or representation learning, without explicitly characterizing post-action resource structures.

In card games, CQN hierarchically selects a whole-hand decomposition before choosing an action~\citep{you2020combinatorial}; AP-MCTS combines public-tree Monte Carlo search with action prediction~\citep{apmcts}; DouZero and DanZero jointly encode information states and legal actions via deep Monte Carlo estimation~\citep{douzero,danzero}; Luo and Tan~\citep{luo2024improved} apply minimum combination search (MCS) to count the fewest plays required by a post-action hand; and DanZero+ filters candidates with a pretrained value network prior to PPO selection~\citep{danzeroplus}. Unlike whole-hand decomposition, pure minimum-step counting, or black-box pretrained filtering, CardKS re-arranges the residual hand induced by each legal action under a unified, interpretable linear structural-value function that integrates group burden, preserved combination assets, and contextual control potential. Calibrated from human-expert references, this ranker supplies both a compact Top-$K$ support and explicit structural summaries to a candidate-conditioned PPO Actor--Critic, allowing structural reasoning to guide both upstream retrieval and downstream long-horizon selection.

\section{Method}
\label{sec:method-zh}

\begin{figure}[tbp]
    \centering
    \makebox[\textwidth][c]{\includegraphics[width=1.04\textwidth]{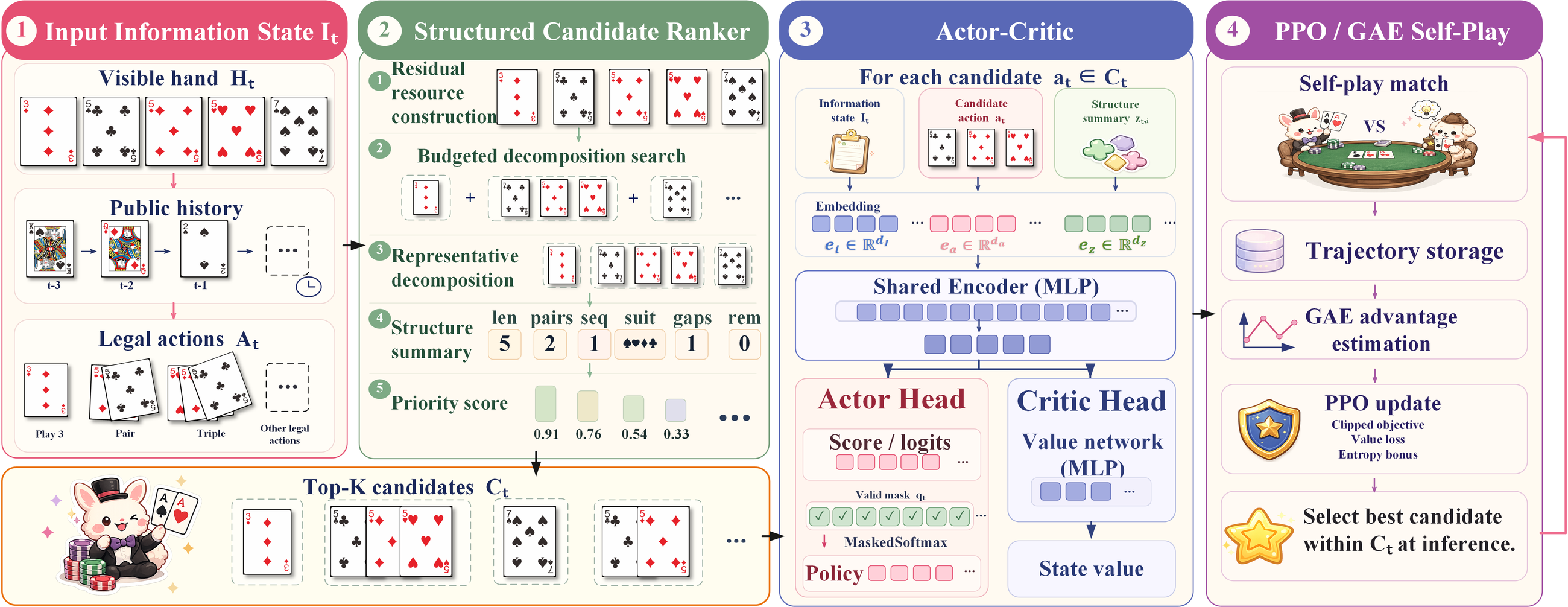}}
    \caption{%
    Overview of the proposed CardKS framework.
    A structure-aware ranker evaluates the residual hand induced by each legal action and retrieves Top-$K$ candidates, after which a candidate-conditioned Actor--Critic learns long-term action selection through PPO self-play.%
    }
    \label{fig:cardks_framework}
\end{figure}

CardKS unifies structural value--guided candidate retrieval with candidate-conditioned policy learning for imperfect-information card games with large combinatorial action spaces (Figure~\ref{fig:cardks_framework}). At each decision point, the retrieval module evaluates how every legal action reorganizes the acting player's visible remaining resources and compresses the legal set into a compact Top-$K$ support together with explicit structural summaries. A candidate-conditioned Actor--Critic then selects among the retained candidates through online PPO self-play. Across games, CardKS transfers this decision-construction pipeline---post-action hand arrangement, linear structural-value scoring with bounded search, human-informed weight calibration, and candidate-conditioned PPO---while adapting legal combinations, resource transitions, and structural features to each game's rules.

Under partial observability, an agent accesses only its own private hand, public play history, and rule-defined legal actions, without observing opponents' hidden cards or unrevealed deck orderings. Let $\mathcal I_t$ denote the observable information state at step $t$, $\mathcal A_t$ the legal action set, and $\mathcal C_t$ the ordered Top-$K$ candidate set returned by the retrieval module. The downstream policy $\pi_\theta$ operates strictly over this restricted support:
\begin{equation}
\begin{gathered}
\mathcal C_t \subseteq \mathcal A_t,\\
\operatorname{supp}\pi_{\theta}(\cdot\mid\mathcal I_t,\mathcal C_t) \subseteq \mathcal C_t.
\end{gathered}
\label{eq:restricted-support-zh}
\end{equation}
Because any action excluded from $\mathcal C_t$ cannot be explored or recovered during downstream self-play, candidate construction establishes the effective action-space ceiling for long-horizon policy optimization.

\subsection{Structural Value--Guided Candidate Retrieval}
\label{sec:candidate-ranker-zh}

\paragraph{Evaluate Combinations, Not Merely Cards.}
In combinatorial shedding games such as GuanDan and DouDizhu, raw card count poorly reflects the actual burden of finishing a hand: five remaining cards may form a single full house or straight played in one turn, or fragment into several isolated plays. For instance, when holding \texttt{4-5-6-7-8} and a Red Joker against an opponent's single \texttt{3}, playing \texttt{8} reduces card count by one but shatters the five-card straight into four disconnected singles; playing the Red Joker consumes a top control asset while keeping the straight intact as a single play; and \textsc{Pass} preserves all assets but forfeits current initiative and shedding progress. Similarly, organizing \texttt{44 55 888 AA} as \texttt{44 | 88855 | AA} rather than playing \texttt{88844} immediately sacrifices three-card reduction on the current turn to preserve a full house alongside \texttt{AA} as a high-pair route to regain the lead.

CardKS captures these trade-offs by evaluating each action through the \emph{arrangements} of its residual hand. For game $g$, let $\mathcal H_t\subseteq\mathcal I_t$ denote the acting player's visible hand multiset (accounting for duplicate physical cards in two-deck GuanDan) and $\mathcal G_g$ the set of game-legal combinations (primitive groups), including atomic single-card groups that ensure every hand admits at least one valid cover. Applying legal action $a\in\mathcal A_t$ deterministically yields the post-action residual hand
\[
\mathcal H_{t,a}'=\mathcal T_g(\mathcal H_t,a),
\]
where the rule transition $\mathcal T_g$ removes only the visible cards consumed by $a$ (e.g., \textsc{Pass} leaves $\mathcal H_{t,a}'=\mathcal H_t$) without sampling hidden opponent hands or future draws. An \emph{arrangement} (or residual partition) $P$ is a disjoint complete cover of $\mathcal H_{t,a}'$ by legal combinations:
\begin{equation}
\mathfrak P_g(\mathcal H_{t,a}')
=
\left\{
\{G_j\}_{j=1}^{m}
\;\middle|\;
G_j\in\mathcal G_g,\;
\biguplus_{j=1}^{m}G_j=\mathcal H_{t,a}'
\right\},
\label{eq:residual-decomposition-zh}
\end{equation}
where $\biguplus$ denotes multiset disjoint union so each physical card (including wildcard level cards in GuanDan) is assigned to exactly one group in $P$. In Gin Rummy, arrangements describe meld organization (same-rank sets and same-suit runs) and unmatched deadwood singles rather than one combination played per outgoing turn.

\paragraph{Linear Structural-Value Function.}
To evaluate candidate actions and their residual arrangements transparently, we define an interpretable linear structural-value function over game-adapted feature blocks:
\begin{equation}
V_{\mathbf w_g}(P\mid\mathcal I_t,a)
=-w_{N,g} N_g(P)
+\mathbf w_{A,g}^\top\mathbf A_g(P)
+\mathbf w_{C,g}^\top\mathbf C_g(\mathcal I_t,a,P),
\label{eq:linear-structural-value}
\end{equation}
where $\mathbf w_g=(w_{N,g},\mathbf w_{A,g},\mathbf w_{C,g})$ denotes the calibrated weight vector. Here, $N_g(P)$ measures remaining \emph{group burden} (the number of groups $|P|$ needed to clear the residual hand, or deadwood/group burden in Gin Rummy, penalized with $w_{N,g}>0$); $\mathbf A_g(P)$ characterizes \emph{preserved combination assets} (group-type tiers, rank strength, bombs/rockets or completed melds, minus singleton fragmentation debt); and $\mathbf C_g(\mathcal I_t,a,P)$ captures \emph{context-dependent control and action effects}. Group burden and combination assets form the core structural evaluation, while $\mathbf C_g$ differentiates arrangements of comparable size by their tactical utility in $\mathcal I_t$---including arrangement-dependent initiative-retake potential (e.g., retaining a dominant group in the active trick dimension) and group-breaking cost relative to $\mathcal H_t$, alongside action-level terms such as current trick control, proactive lead progress, bomb/control expenditure, \textsc{Pass} pressure under opponent low-hand risk, and terminal hand-clearing bonuses. Conditioning $\mathbf C_g$ on $(a,\mathcal I_t)$ ensures that \textsc{Pass} is not trivially favored merely for retaining more cards. Crucially, $V_{\mathbf w_g}$ serves as a fast ranking surrogate for support construction, distinct from the PPO critic's expected-return estimate.

\paragraph{Bounded DFS Arrangement Search, Pruning, and Scoring.}
Because $\mathfrak P_g(\mathcal H_{t,a}')$ grows combinatorially in large hands, CardKS searches feasible arrangements via bounded depth-first search (DFS) over legal groups $\mathcal G_g$. At each recursion step, DFS branches on the first uncovered physical card $x\in U$ to eliminate permutation duplicates, always seeding the candidate pool with the atomic singleton cover $\mathrm{AtomicCover}(\mathcal H_{t,a}')$ to guarantee feasibility within node/cover budget $B$. During traversal, let $m$ denote the minimum group count found so far; DFS restricts expansion to a compact hand-count window $[m, m+n]$ (e.g., $n\in\{1,3\}$ for large hands) and prunes partial branches whose optimistic structural-value upper bounds---derived from the minimum achievable remaining group burden and potential asset and control gains---cannot surpass the best arrangement already discovered. This search reorganizes only the acting player's visible residual cards rather than simulating future opponent responses.

Each legal action receives the highest structural value found within its searched arrangement set $\widehat{\mathfrak P}_{t,a}^{B}$ and is summarized for policy learning as
\begin{equation}
\begin{aligned}
P_{t,a}^{\star}
&\in
\operatorname*{arg\,max}_{P\in\widehat{\mathfrak P}_{t,a}^{B}}
V_{\mathbf w_g}(P\mid\mathcal I_t,a),\\
r_{t,a}
&=
V_{\mathbf w_g}(P_{t,a}^{\star}\mid\mathcal I_t,a),\\
\mathbf z_{t,a}
&=
\Phi_g(\mathcal I_t,a,\mathcal H_{t,a}',P_{t,a}^{\star}),
\end{aligned}
\label{eq:structured-candidate-score-zh}
\end{equation}
where $\Phi_g$ extracts a fixed-dimensional structural summary containing the composite priority $r_{t,a}$, decomposed burden/asset/control sub-scores, group-breaking penalties, and residual group-type counts. Thus, each action is judged by the best arrangement tailored to its own post-action hand rather than a single pre-action split imposed across all moves. Before truncation, $\mathrm{Canonicalize}_g$ merges rule-equivalent actions that yield identical trick strength and equivalent residual structures (e.g., suit-interchangeable plays that do not alter straight-flush or wildcard availability), retaining the highest-scoring representative and outputting the top $K$ candidates $\mathcal C_t$ and summaries $\mathcal Z_t$ (Algorithm~\ref{alg:candidate-ranking-zh}).

\begin{algorithm}[htbp]
\caption{Structural Value--Guided Candidate Retrieval}
\label{alg:candidate-ranking-zh}
\small
\begin{algorithmic}[1]
\Require \begin{minipage}[t]{\dimexpr\linewidth-5em\relax}Game $g$, information state $\mathcal I_t$, legal actions $\mathcal A_t$, search budget $B$, hand-count window $n$, candidate size $K$\end{minipage}
\Ensure Candidates $\mathcal C_t$ and structural summaries $\mathcal Z_t$

\State Extract visible hand resources $\mathcal H_t$ from $\mathcal I_t$
\State $\mathcal S_t\gets\varnothing$

\ForAll{$a\in\mathcal A_t$}
    \State $\mathcal H_{t,a}'\gets\mathcal T_g(\mathcal H_t,a)$
    \State $\widehat{\mathfrak P}_{t,a}^{B}\gets \{\mathrm{AtomicCover}(\mathcal H_{t,a}')\} \cup \mathrm{BoundedDFS}_g(\mathcal H_{t,a}',B,n)$
    \State $P_{t,a}^{\star}\gets \operatorname*{arg\,max}_{P\in\widehat{\mathfrak P}_{t,a}^{B}} V_{\mathbf w_g}(P\mid\mathcal I_t,a)$
    \State $r_{t,a}\gets V_{\mathbf w_g}(P_{t,a}^{\star}\mid\mathcal I_t,a)$
    \State $\mathbf z_{t,a}\gets \Phi_g(\mathcal I_t,a,\mathcal H_{t,a}',P_{t,a}^{\star})$
    \State $\mathcal S_t\gets \mathcal S_t\cup\{(a,r_{t,a},\mathbf z_{t,a})\}$
\EndFor

\State $\widetilde{\mathcal S}_t\gets \mathrm{Canonicalize}_g(\mathcal S_t)$
\State $(\mathcal C_t,\mathcal Z_t)\gets \mathrm{TopK}(\widetilde{\mathcal S}_t,K)$
\State \Return $\mathcal C_t,\mathcal Z_t$
\end{algorithmic}
\end{algorithm}

\paragraph{Human-Informed Calibration and Transfer.}
Domain knowledge supplies interpretable feature definitions and prior weights, while logged trajectories from top-tier human players provide behavioral references for calibrating $\mathbf w_g$. At decision point $t$, let $\mathcal A_t^{+}\subseteq\widetilde{\mathcal A}_t$ denote the canonicalized set containing the expert's chosen action and its rule-equivalent alternatives. Coefficients are calibrated via supervised ranking fitting over complete-game training splits using the multi-positive listwise objective
\begin{equation}
\mathcal L_{\mathrm{rank}}(t)
=
-\log
\frac{
\sum_{a\in\mathcal A_t^{+}}\exp(r_{t,a}/\tau)
}{
\sum_{a\in\widetilde{\mathcal A}_t}\exp(r_{t,a}/\tau)
},
\label{eq:candidate-ranking-loss-zh}
\end{equation}
with temperature $\tau$, and validated by expert candidate coverage $\operatorname{Recall}@K$ on held-out games. Human demonstrations are not treated as provably optimal labels; rather, aligning with expert references establishes a high empirical quality floor that reduces the risk of pruning strategically vital candidates. Once calibrated, $\mathbf w_g$ is frozen throughout PPO self-play. Extending CardKS to another combinatorial game requires only adapting $\mathcal G_g$, $\mathcal T_g$, and the feature blocks $(N_g,\mathbf A_g,\mathbf C_g)$---for example, in Japanese Mahjong, $N_g$ corresponds to shanten distance (remaining groups to win), $\mathbf A_g$ evaluates melds, pairs, quadruplets, and yaku potential, and $\mathbf C_g$ incorporates improving-tile availability, dora, winds, opponent riichi threats, and score context.

\subsection{Candidate-Conditioned Policy Learning}
\label{sec:candidate-policy-zh}

Given the retrieved candidates $\mathcal C_t=\{a_{t,i}\}_{i=1}^{m_t}$ and structural summaries $\mathcal Z_t=\{\mathbf z_{t,i}\}_{i=1}^{m_t}$ ($m_t\leq K$), the candidate-conditioned Actor--Critic (Figure~\ref{fig:cardks_framework}) learns long-horizon selection during self-play with the ranker held fixed.

In the Shared Encoder module, a state encoder $E_I$ maps $\mathcal I_t$ to a context representation $\mathbf h_t$, while a position-independent candidate encoder $E_C$ shares parameters across all $K$ slots to jointly encode each candidate action $a_{t,i}$ and its residual-structure summary $\mathbf z_{t,i}$ into $\mathbf e_{t,i}$. The Actor head $f_\theta$ scores each state--candidate pair:
\begin{equation}
\begin{aligned}
\mathbf h_t &= E_I(\mathcal I_t),\\
\mathbf e_{t,i} &= E_C(a_{t,i},\mathbf z_{t,i}),\\
\ell_{t,i} &= f_\theta(\mathbf h_t,\mathbf e_{t,i}),\\
\pi_\theta(i\mid\mathcal I_t,\mathcal C_t,\mathcal Z_t)
&=
\frac{q_{t,i}\exp(\ell_{t,i})}
{\sum_{j=1}^{K}q_{t,j}\exp(\ell_{t,j})},
\end{aligned}
\label{eq:candidate-policy-zh}
\end{equation}
where $q_{t,i}\in\{0,1\}$ masks padded slots when $m_t<K$. Sharing $E_C$ and $f_\theta$ across slots makes $\pi_\theta$ permutation-equivariant to candidate ordering; a sampled slot $i_t$ maps back to the environment move $a_t=\mathcal C_t[i_t]$.

The Critic head $f_V$ aggregates valid candidate embeddings via masked-mean pooling to estimate the long-horizon expected return:
\begin{equation}
\bar{\mathbf e}_t
=
\frac{\sum_{i=1}^{K}q_{t,i}\mathbf e_{t,i}}
{\sum_{i=1}^{K}q_{t,i}},
\qquad
V_\psi(\mathcal I_t,\mathcal C_t,\mathcal Z_t)
=
f_V(\mathbf h_t,\bar{\mathbf e}_t),
\label{eq:candidate-value-zh}
\end{equation}
which is order-invariant over $\mathcal C_t$ and fundamentally distinct from the upstream structural priority $r_{t,a}$.

Policies are optimized via online PPO self-play~\citep{ppo}. Generalized Advantage Estimation (GAE)~\citep{gae} is computed along each player's own decision trajectory $(t_0,t_1,\dots)$ across intervening opponent/teammate turns using temporal-difference residuals $\delta_{t_l}=R_{t_l}+\gamma V_\psi(s_{t_{l+1}})-V_\psi(s_{t_l})$ weighted by $(\gamma\lambda)^l$. Terminal rewards $R_T$ follow each game's competitive objective: team finishing-order promotion points in $\{\pm1,\pm2,\pm3\}$ for GuanDan, win/loss outcome scaled by bomb and rocket multipliers for DouDizhu, and normalized terminal deadwood/knock/undercut payoff difference for Gin Rummy. The joint training objective is
\begin{equation}
\mathcal L
=
-\mathcal L_{\mathrm{clip}}
+\beta_V\mathcal L_V
-\beta_H\mathcal H(\pi_\theta),
\label{eq:ppo-objective-zh}
\end{equation}
combining the clipped surrogate $\mathcal L_{\mathrm{clip}}$, value regression loss $\mathcal L_V$, and valid-slot entropy bonus $\mathcal H(\pi_\theta)$. Unlike greedy structural selection ($\arg\max_a r_{t,a}$), PPO can deliberately choose a lower-ranked structural candidate when long-term team coordination or delayed bomb deployment yields higher expected return. At evaluation, CardKS acts deterministically via $\arg\max_i \pi_\theta(i\mid\mathcal I_t,\mathcal C_t,\mathcal Z_t)$.

\FloatBarrier
\section{Experiments}
\label{sec:experiments-zh}

\paragraph{Evaluation Protocols and Metrics.}
All evaluations use fixed rules, paired deals or seeds, and role swapping to control card and seat variance. Language-model (LM) baselines follow LLM4Card settings and budgets~\citep{llm4card}; the legal action space is unchanged except in the candidate-setting analysis.
\needspace{2\baselineskip}\textbf{GuanDan.} Two DanKS agents partner against two copies of the same opponent policy. Specialized baselines use 5,000 paired configurations with partnership swapping (10,000 promotion matches from level 2 to level A); LM baselines use 20 matches. We report Game WR, Round WR, and mean round value in $\{\pm1,\pm2,\pm3\}$.
\needspace{2\baselineskip}\textbf{DouDizhu.} Bidding is disabled, and each deal is evaluated under swapped roles. Specialized and LM baselines use 5,000 and 500 paired deals (10,000 and 1,000 games), respectively. We report WP, ADP, and role-specific win rates~\citep{douzero,perfectdou}, with ADP incorporating bomb and rocket multipliers.
\needspace{2\baselineskip}\textbf{Gin Rummy.} Specialized and LM baselines use 5,000 and 50 paired seeds (10,000 and 100 hands), respectively, with seat swapping. We report Method WR, Positive Reward Rate, mean RLCard payoff, and seat-specific results~\citep{llm4card,rlcard}; multiple metrics are necessary because Knock and Undercut can decouple winners from reward signs.
Paired-board bootstrap analysis against rule baselines confirms that win-rate estimator variance drops markedly with evaluation scale---for example, for DanKS at 500, 1,000, and 5,000 matches, 95\% intervals narrow from $61.80\text{--}69.80\%$ to $63.00\text{--}68.60\%$ and $64.56\text{--}67.04\%$ (variances $4.04$, $2.02$, and $0.40\,\text{pp}^2$; full three-game stability tables are in the appendix), justifying our main-text evaluation budgets.

\paragraph{Datasets.}
We construct KSCB from human-play logs collected on a large public commercial card-game platform between April 2024 and July 2026, defining human experts as the top 10\% of active players ranked by a composite of activity level, coin-arena holdings, and historical win rate. A written agreement authorizes their research use and the public release of derived, de-identified records. Before researcher access, account, device, network, chat, and other identifying fields were removed, and player identities were replaced with random identifiers. We retain only complete trajectories that our rule engine can deterministically replay with consistent action legality, state transitions, card conservation, and terminal outcomes. Each action is converted into a decision point containing the observable state, legal actions, and logged choice. KSCB contains 1,305 complete GuanDan promotion matches (1,217,604 decisions), 14,878 completed GuanDan rounds (1,222,259 decisions), and 947 complete DouDizhu games (28,083 decisions).
For Gin Rummy, we apply the same validation procedure to the public Arkadium dataset~\citep{arkadium_ginrummy_2026}. All fitting, validation, and held-out coverage splits are strictly partitioned by complete matches or games. Human data support ranker calibration, candidate-coverage evaluation, and expert-agreement analysis; final policies are trained independently through online self-play. The unified CardKS framework (including KSPlay and KSCB) and the dedicated GuanDan agent DanKS are publicly available at \url{https://github.com/Calix-L/CardKS} and \url{https://github.com/Calix-L/DanKS}. KSCB is released under CC BY-NC 4.0, while the original logs and identity mappings remain private; commercial use requires separate permission. Further details are provided in the appendix.

\paragraph{Baselines.}
We evaluate specialized baselines using their public implementations, released checkpoints, and official configurations where available, under the same rules and role-swapping protocols as CardKS. For language-model baselines, \textbf{Prompt-only} acts directly from prompts without trajectory fine-tuning, while \textbf{Qwen2.5-7B-Instruct-single} is fine-tuned on trajectories from one game, in contrast to the multitask \textit{mix} variant.

For GuanDan, we compare against the deep Monte Carlo method DanZero~\citep{danzero}, its candidate-level PPO extension DanZero+~\citep{danzeroplus}, and the rule-based RuleBot-ai2. DouDizhu baselines include DouZero~\citep{douzero}, PerfectDou with privileged-information critic training~\citep{perfectdou}, the decomposition-based CQN~\citep{you2020combinatorial}, and the rule-based and random agents from RLCard~\citep{rlcard}. Gin Rummy baselines comprise the RLCard random and novice rule agents~\citep{rlcard}, the transferred Indian Rummy policy IRumAI~\citep{irumai}, and the EAAI DNN Heuristic and Dual Inception agents~\citep{eaai_gin}.

\begin{table}[htbp]
\centering
\small
\renewcommand{\arraystretch}{1.12}
\renewcommand{\tabularxcolumn}[1]{m{#1}}
\captionsetup[subtable]{position=bottom,font=small}

\begin{subtable}{0.86\textwidth}
\centering
\setlength{\tabcolsep}{8pt}
\begin{tabularx}{\linewidth}{@{} >{\raggedright\arraybackslash}X rrr @{}}
\toprule
Opponent & Game WR & Round WR & Mean Round Value \\
\midrule
DanZero                     &  71.50\% &  52.60\% & 0.1190 \\
DanZero+                    &  96.50\% &  69.95\% & 1.2991 \\
RuleBot-ai2                 &  65.80\% &  56.05\% & 1.2420 \\
\midrule
Prompt-only                 & 100.00\% & 100.00\% & 3.0000 \\
Qwen2.5-7B-Instruct-single  & 100.00\% &  76.88\% & 1.6063 \\
\bottomrule
\end{tabularx}
\caption{DanKS in complete GuanDan promotion matches.}
\label{tab:main-guandan-zh}
\end{subtable}

\vspace{0.85em}

\begin{subtable}{0.86\textwidth}
\centering
\setlength{\tabcolsep}{8pt}
\begin{tabularx}{\linewidth}{@{} >{\raggedright\arraybackslash}X rrrr @{}}
\toprule
Opponent & WP & ADP & Landlord WP & Peasant WP \\
\midrule
RandomAgent                 & 98.96\% & 3.1159 & 98.45\% & 99.47\% \\
CQN                         & 82.85\% & 2.3298 & 80.04\% & 85.65\% \\
DouZero                     & 54.00\% & 0.1953 & 50.50\% & 57.50\% \\
PerfectDou                  & 53.00\% & 0.1125 & 49.80\% & 56.20\% \\
RLCard RuleAgentV1          & 86.90\% & 2.1922 & 85.52\% & 88.27\% \\
\midrule
Prompt-only                 & 97.60\% & 2.9900 & 96.40\% & 98.80\% \\
Qwen2.5-7B-Instruct-single  & 87.40\% & 2.0760 & 87.60\% & 87.20\% \\
\bottomrule
\end{tabularx}
\caption{DouKS against DouDizhu baselines.}
\label{tab:main-dou-zh}
\end{subtable}

\vspace{0.85em}

\begin{subtable}{0.86\textwidth}
\centering
\setlength{\tabcolsep}{8pt}
\begin{tabularx}{\linewidth}{@{} >{\raggedright\arraybackslash}X rrr @{}}
\toprule
Opponent & Method WR & Positive Rate & Mean Payoff \\
\midrule
RandomAgent                 & 99.35\% & 99.37\% & 0.231641 \\
GinRummyNoviceRuleAgent     & 74.49\% & 74.42\% & 0.101117 \\
IRumAI                      & 58.37\% & 58.22\% & 0.018623 \\
EAAI DNN Heuristic          & 54.59\% & 66.91\% & 0.066000 \\
EAAI Dual Inception         & 57.87\% & 68.57\% & 0.076190 \\
\midrule
Prompt-only                 & 98.00\% & 98.00\% & 0.247200 \\
Qwen2.5-7B-Instruct-single  & 93.00\% & 93.00\% & 0.184900 \\
\bottomrule
\end{tabularx}
\caption{RummyKS under the Gin Rummy single-hand protocol.}
\label{tab:main-rummy-zh}
\end{subtable}

\caption{Head-to-head evaluation results of DanKS, DouKS, and RummyKS against their corresponding baselines.}
\label{tab:main-results}
\end{table}

\paragraph{Implementation Details.}
We instantiate CardKS as DanKS, DouKS, and RummyKS for GuanDan, DouDizhu, and Gin Rummy, respectively. Each combines a game-adapted candidate ranker with the same two-layer MLP Actor--Critic architecture under a unified initialization. Candidate ranking incorporates game-specific combinatorial semantics, structural features, role relations, and safety constraints; subsequent policy parameters are optimized independently through online self-play.

All default instances use structured Top-10 candidates ($K=10$), bounded residual arrangement search (retaining up to $8$ top covers per action with exact DFS and a minimum hand-count window $[m,m+1]$ capped at $256$ covers for hands of $\ge 21$ cards), and deterministic inference. Their state/candidate feature dimensions are $122/117$, $165/89$, and $283/90$, respectively, with task-specific projections into a shared two-layer MLP hidden space ($256/192$ hidden units). DouKS maintains separate Landlord and Peasant policies, whereas RummyKS shares parameters across seats. PPO uses $\gamma=0.99$, GAE $\lambda=0.95$, and a clipping range of $0.08$. For DanKS, DouKS, and RummyKS, AdamW learning rates are $(10^{-5},10^{-4},10^{-4})$, mini-batch sizes are $(8192,8192,1024)$, and PPO epochs are $(1,4,4)$, respectively.

Experiments run on 192 Intel Xeon Platinum 8468 CPU cores and eight NVIDIA H100 GPUs. Training uses approximately $5.13\times10^8$, $6.48\times10^8$, and $1.46\times10^9$ effective player decisions, respectively. Language-model experiments use Qwen2.5-7B-Instruct: Prompt-only performs no trajectory fine-tuning, while each single-game variant is independently fine-tuned for one epoch using LoRA ($r=8$, $\alpha=16$), global batch size $128$, and cosine learning-rate decay~\citep{llm4card}.

\subsection{Comparison with Existing Methods}
\label{sec:main-results-zh}

Table~\ref{tab:main-results} compares CardKS with learning-based, rule-based, and prompt-based baselines using game-specific win-rate and payoff metrics.

Across all three games, CardKS achieves above-parity win rates against representative domain-specific baselines. DanKS wins 71.5\% of complete promotion matches against DanZero, while DouKS achieves a 54.0\% win rate against DouZero and RummyKS reaches 58.37\% against IRumAI. The improvement in DouDizhu is more role-dependent: DouKS performs particularly well as the peasant, achieving 57.50\% and 56.20\% win rates against DouZero and PerfectDou, respectively, while remaining competitive as the landlord. RummyKS also outperforms both EAAI agents, with payoff-based metrics consistently supporting the win-rate results. These findings demonstrate that structure-aware candidate decision-making generalizes across cooperative, asymmetric-role, and two-player card games without relying on game-specific interaction structures.

\subsection{Ablation Study}
\label{sec:ablation-zh}

We evaluate the roles of structural candidate retrieval, policy-side structural inputs, and learned policy selection against fixed rule-based opponents: RuleBot-ai2 for GuanDan, RLCard RuleAgentV1 for DouDizhu, and GinRummyNoviceRuleAgent for Gin Rummy. First, three non-learned selection baselines probe the retrieved Top-10 support directly: \textbf{TopK-Top1} greedily plays the highest-ranked candidate ($\arg\max_a r_{t,a}$), \textbf{TopK-Random} samples uniformly within Top-10, and \textbf{Legal-Random} samples uniformly over all legal actions.

To disentangle upstream structural retrieval from downstream policy-side structural representations without confounding two component changes, we examine three orthogonal structural ablations:
(1) \textbf{w/o Policy Structure} retains the full structural ranker and identical ordered Top-10 candidates, but masks explicit residual-structure features (group burden, preserved assets, initiative-retake scores, group-breaking penalties, and residual group histograms) in the policy input while stripping arrangement-dependent terms from the input composite score;
(2) \textbf{w/o Retrieval Structure} replaces upstream structural retrieval with a deterministic non-residual ranker that scores legal actions solely by action combination strength and public game-state context (without post-action arrangement search), while restoring complete residual-structure features and composite scores to the downstream policy for the retrieved Top-10; and
(3) \textbf{w/o Residual Structure} applies both interventions simultaneously, using the non-residual action/public-state ranker alongside masked policy-side structural inputs.

Table~\ref{tab:ablation-zh} reports both frozen-policy inference interventions across all three games (Panel~A, where the full pretrained policy checkpoint is tested without retraining) and equal-budget independent retraining from scratch on GuanDan (Panel~B, where each structural variant is retrained for $90{,}000$ PPO updates---$\approx 3.0\times 10^8$ effective decisions---from identical initialization and evaluated over $500$ paired deals / $1{,}000$ swapped-seat games).

\begin{table}[htbp]
\centering
\small
\renewcommand{\arraystretch}{1.12}
\setlength{\tabcolsep}{10pt}
\begin{tabular*}{0.84\textwidth}{@{\extracolsep{\fill}}lccc@{}}
\toprule
\multicolumn{4}{@{}l}{\textit{Panel A: Selection baselines \& frozen-policy interventions}} \\
\midrule
Method & GuanDan & DouDizhu & Gin Rummy \\
\midrule
\textbf{CardKS (Full)}             & \textbf{65.80\%} & \textbf{86.90\%} & \textbf{74.49\%} \\
TopK-Top1 (Greedy Ranker)          & 16.40\% & 54.30\% & 55.40\% \\
TopK-Random                        &  3.53\% & 11.83\% &  0.97\% \\
Legal-Random                       &  1.93\% &  5.60\% &  0.80\% \\
w/o Policy Structure (frozen)      &  2.60\% & 11.50\% & 17.90\% \\
w/o Retrieval Structure (frozen)   &  9.10\% & --      & --      \\
w/o Residual Structure (frozen)    &  0.20\% &  7.80\% & 20.24\% \\
\midrule
\multicolumn{4}{@{}l}{\textit{Panel B: Equal-budget retraining from scratch (GuanDan)}} \\
\midrule
w/o Policy Structure (retrained)    & 43.70\% & -- & -- \\
w/o Retrieval Structure (retrained) & 36.80\% & -- & -- \\
w/o Residual Structure (retrained)  & 21.00\% & -- & -- \\
\bottomrule
\end{tabular*}
\caption{Win rates of CardKS and ablated variants against fixed rule-based opponents. Panel~A evaluates selection baselines and inference-time interventions on the frozen full model; Panel~B retrains the three orthogonal structural ablations under equal PPO budgets on GuanDan.}
\label{tab:ablation-zh}
\end{table}

In Panel~A, all three games exhibit a consistent hierarchy among selection baselines: TopK-Random outperforms Legal-Random, TopK-Top1 brings substantial gains by following structural rankings, and full CardKS further surpasses greedy TopK-Top1 by $49.40$, $32.60$, and $19.09$ percentage points, confirming that PPO self-play is essential for long-horizon choices beyond immediate structural scores. Under frozen-policy interventions, masking policy structure or replacing structural retrieval causes severe degradation (e.g., dropping GuanDan win rate to $2.60\%$ and $9.10\%$), reflecting the pretrained policy's reliance on its training-time feature and candidate distributions.

Crucially, Panel~B isolates the true learnable contribution of each module under fair retraining. Even when PPO is retrained from scratch with complete policy-side structural features, replacing structural retrieval with action/public-state ranking (\textbf{w/o Retrieval Structure}) reduces GuanDan win rate by $29.00$ percentage points ($65.80\%\rightarrow 36.80\%$), demonstrating that valuable structure-preserving actions lost during upstream filtering cannot be recovered by downstream learning. Conversely, keeping structural Top-10 candidates while masking explicit structural inputs (\textbf{w/o Policy Structure}) reaches $43.70\%$ ($-22.10$ points vs.\ full DanKS), showing that structured retrieval alone already supplies a strong action support, while explicit residual summaries remain vital for context-dependent discrimination. Removing structure from both stages (\textbf{w/o Residual Structure}) collapses performance to $21.00\%$, confirming strong complementarity between structural retrieval and structure-conditioned policy learning.

\subsection{Candidate Support Quality and Sensitivity to Budget $K$}
\label{sec:candidate-quality-zh}

\paragraph{Action-Space Distribution Across Stages and Modes.}
Across full trajectories, aggregate median legal-action counts ($5$ in GuanDan and $3$ in DouDizhu) are heavily pulled down by constrained \emph{following} turns ($82.95\%$ of GuanDan decisions and $77.20\%$ of DouDizhu decisions), where players must beat the active combination type or \textsc{Pass}. Stratifying decisions by remaining-hand stage---early ($>\!2/3$ of initial cards), mid ($1/3\text{--}2/3$), and late ($\le\!1/3$)---and play mode reveals severe combinatorial branching whenever an agent holds the \emph{lead} ($17.05\%$ in GuanDan; $22.80\%$ in DouDizhu): median legal actions across early/mid/late stages reach $245/48/7$ for GuanDan leads (vs.\ $7/2/1$ for follows) and $41/13/3$ for DouDizhu leads (vs.\ $2/2/1$ for follows). Thus, candidate pruning operates primarily on high-leverage lead and early/mid-game tactical states where combinatorial choices shape subsequent rounds.

\paragraph{Overall vs.\ Pruned-State Expert Coverage.}
Table~\ref{tab:candidate-recall-zh} evaluates expert-action retention on held-out decision points under two protocols. Panel~A reports overall coverage across all non-trivial held-out states ($|\mathcal A_t|\ge 2$), where Top-10 retains $97.30\text{--}100.00\%$ of expert-equivalent decisions. However, because states with $|\mathcal A_t|\leq K$ are retained without truncation, overall recall can overstate pruning accuracy. Panel~B therefore isolates \emph{genuinely pruned high-branching states} using a unified common denominator ($|\mathcal A_t|>20$, ensuring active truncation across all evaluated cutoffs $K\in\{3,5,10,20\}$; in Gin Rummy, $|\mathcal A_t|$ rarely exceeds $20$, whereas over its $11{,}884$ states with $|\mathcal A_t|>10$, R@3/5/10 are $68.07\%/86.03\%/98.62\%$, alongside $90.16\%$ for DanKS and $86.04\%$ for DouKS at $|\mathcal A_t|>10$).

\begin{table}[htbp]
\centering
\small
\renewcommand{\arraystretch}{1.12}

\begin{tabular*}{0.84\textwidth}{@{\extracolsep{\fill}}lcccc@{}}
\toprule
\multicolumn{5}{@{}l}{\textit{Panel A: Overall held-out states ($|\mathcal A_t|\ge 2$)}} \\
\midrule
Ranker (decisions) & R@1 & R@3 & R@5 & R@10 \\
\midrule
DanKS (32,174)   & 57.38\% & 86.40\% & 93.09\% &  97.30\% \\
DouKS (10,528)   & 49.00\% & 85.00\% & 95.00\% &  99.00\% \\
RummyKS (21,783) & 41.00\% & 79.00\% & 94.00\% & 100.00\% \\
\bottomrule
\end{tabular*}

\vspace{0.7em}

\begin{tabular*}{0.84\textwidth}{@{\extracolsep{\fill}}lccccc@{}}
\toprule
\multicolumn{6}{@{}l}{\textit{Panel B: High-branching pruned states ($|\mathcal A_t|>K$, common $|\mathcal A_t|>20$)}} \\
\midrule
Ranker (decisions) & R@1 & R@3 & R@5 & R@10 & R@20 \\
\midrule
DanKS (4,307) & 37.20\% & 59.30\% & 72.09\% & 84.51\% & 92.64\% \\
DouKS (2,807) & 26.51\% & 47.31\% & 61.88\% & 78.73\% & 93.20\% \\
\bottomrule
\end{tabular*}

\caption{Coverage of expert-equivalent actions on held-out decision points across all multi-action states (Panel~A) and strictly pruned high-branching states (Panel~B).}
\label{tab:candidate-recall-zh}
\end{table}

On strictly pruned states (Panel~B), expanding $K$ from $5$ to $10$ yields substantial coverage gains of $+12.42$ and $+16.85$ percentage points in DanKS and DouKS (reaching $84.51\%$ and $78.73\%$), whereas doubling the budget from $10$ to $20$ exhibits diminishing marginal returns ($+8.13$ and $+14.47$ points).

\paragraph{Sensitivity to Candidate Size $K$ and Compute Trade-off.}
To test how candidate budget $K$ governs end-to-end policy strength and computational cost, we independently retrained GuanDan policies from scratch for $90{,}000$ updates across $K\in\{1,3,5,8,20\}$ and compared them with default $K=10$ against RuleBot-ai2 ($1{,}000$ paired games; Table~\ref{tab:topk-sensitivity}).

\begin{table}[htbp]
\centering
\small
\renewcommand{\arraystretch}{1.12}
\setlength{\tabcolsep}{10pt}
\begin{tabular}{@{}lcccccc@{}}
\toprule
Budget $K$ & $1$ & $3$ & $5$ & $8$ & \textbf{$10$} & $20$ \\
\midrule
Win Rate (\%) & 15.60 & 58.00 & 61.70 & 63.40 & \textbf{65.80} & 65.10 \\
FC MACs (M)   &  0.43 &  0.84 &  1.24 &  1.85 & \textbf{2.26}  &  4.29 \\
\bottomrule
\end{tabular}
\caption{Effect of candidate budget $K$ on retrained GuanDan win rate against RuleBot-ai2 and per-state Actor--Critic fully connected multiply--accumulates (FC MACs).}
\label{tab:topk-sensitivity}
\end{table}

At $K=1$, the policy support collapses to a singleton and PPO cannot alter the ranker's greedy top choice, yielding only $15.60\%$ win rate. Expanding $K$ from $3$ to $10$ steadily improves win rate from $58.00\%$ to $65.80\%$ as PPO gains room to trade off immediate structure against long-term objectives. Further doubling to $K=20$ slightly lowers win rate ($65.10\%$) as noisier tail candidates expand exploration variance, while nearly doubling per-state Actor--Critic forward cost ($228{,}096+202{,}944K$ MACs). Selecting $K=10$ is therefore not claimed as a universal theoretical optimum, but saves $47.34\%$ of fully connected MACs and $50\%$ of candidate tensor memory relative to $K=20$ while achieving peak competitive performance.

\subsection{Effect of Structured Candidates on Language-Model Decisions}
\label{sec:llm-candidate-zh}

We further test whether the retrieved candidates transfer to a different decision maker. We fix the language model, state representation, prompt, and decoding configuration, and vary only the visible action set. \textbf{CardKS-Top10} provides the ten highest-ranked candidates, \textbf{FullLegal} exposes all legal actions, and \textbf{Random-Top10} samples ten legal actions uniformly. Each setting is evaluated against the corresponding rule-based opponent.

\begin{table}[htbp]
\centering
\small
\renewcommand{\arraystretch}{1.12}
\setlength{\tabcolsep}{10pt}
\begin{tabular}{@{}lccr@{ / }l@{}}
\toprule
Candidates & Win Rate (\%) & Primary Metric & \multicolumn{2}{c@{}}{Valid/Fallback (\%)} \\
\midrule
\multicolumn{5}{@{}l}{\textit{GuanDan}} \\
\textbf{CardKS-Top10} & \textbf{12.20} & \textbf{-2.2130} & \textbf{99.73} & \textbf{0.27} \\
FullLegal             &  5.60          & -2.4240          & 99.30          & 0.70 \\
Random-Top10          &  2.60          & -2.6680          & 99.36          & 0.64 \\
\midrule
\multicolumn{5}{@{}l}{\textit{DouDizhu}} \\
\textbf{CardKS-Top10} & \textbf{16.20} & \textbf{-2.0040} & \textbf{86.47} & \textbf{13.53} \\
FullLegal             &  8.90          & -2.3880          & 82.22          & 17.78 \\
Random-Top10          &  6.40          & -2.4860          & 85.65          & 14.35 \\
\midrule
\multicolumn{5}{@{}l}{\textit{Gin Rummy}} \\
\textbf{CardKS-Top10} & \textbf{7.35}  & \textbf{-0.2330} & \textbf{98.96} & \textbf{1.04} \\
FullLegal             &  1.20          & -0.6085          & 97.32          & 2.68 \\
Random-Top10          &  0.50          & -0.6230          & 98.54          & 1.46 \\
\bottomrule
\end{tabular}
\caption{Prompt-only language-model performance under different visible action sets. The primary metric denotes the game-specific payoff measure, and Valid/Fallback reports the percentages of valid and fallback decisions.}
\label{tab:llm-candidate-zh}
\end{table}

Table~\ref{tab:llm-candidate-zh} shows that CardKS-Top10 consistently improves win rate, payoff, and valid-action rate for the unadapted Prompt-only LLM agent. Relative to FullLegal, it increases win rate by 6.60, 7.30, and 6.15 percentage points in GuanDan, DouDizhu, and Gin Rummy, respectively. Random-Top10 performs worse in every game, indicating that the improvement does not result from reducing the action-space size alone. While prompt-only LLMs remain far weaker than self-play RL policies, the structured candidate set provides a cleaner, higher-quality action interface across distinct downstream decision makers.

\subsection{Training Dynamics and Expert Agreement}
\label{sec:training-expert-dynamics-zh}

\begin{figure}[htbp]
  \centering
  \includegraphics[width=0.76\textwidth]{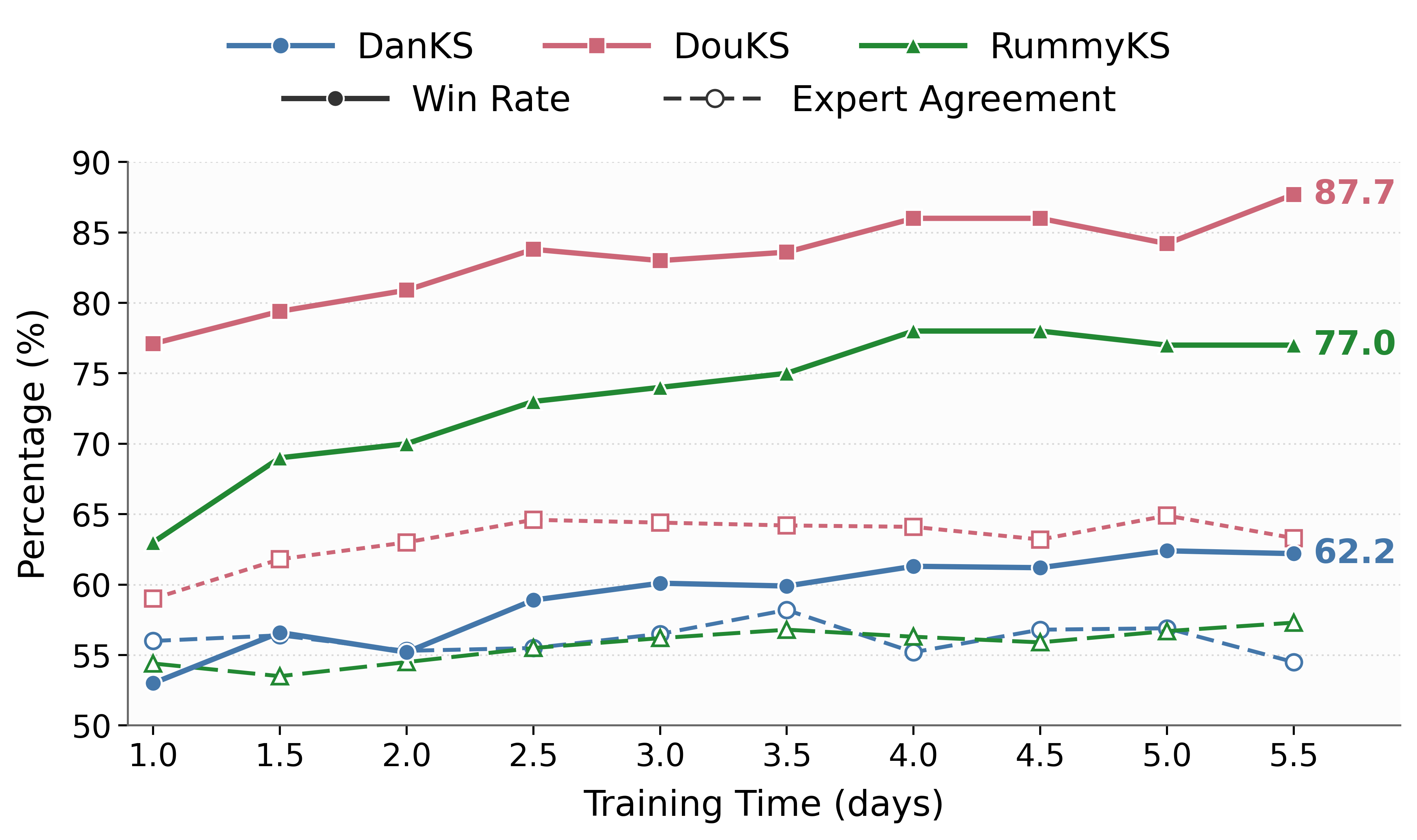}
  \caption{Win rate and end-to-end expert agreement throughout CardKS training. Solid and dashed lines denote win rate and expert agreement, respectively. Circles, squares, and triangles represent DanKS, DouKS, and RummyKS.}
  \label{fig:training-expert-dynamics-zh}
\end{figure}

Because Recall@$K$ evaluates behavioral coverage of expert priors rather than long-term optimality, we jointly track competitive win rate and end-to-end expert agreement---requiring the reference action to be both retrieved in Top-$K$ and chosen by PPO---across self-play training (Figure~\ref{fig:training-expert-dynamics-zh}). All three instances steadily gain competitive strength over a stable expert-aligned support, yet behavioral agreement and policy strength do not move monotonically together. In GuanDan, expert agreement rises early and subsequently declines even as win rate continues climbing---echoing findings in DouZero~\citep{douzero}. Qualitative trajectory inspection reveals that early DanKS checkpoints spend bombs aggressively to seize immediate trick control, whereas later checkpoints learn to conserve bombs (``holding back'') for decisive late-game turns or teammate support. Thus, expert-calibrated retrieval safeguards the candidate support against premature pruning of plausible moves, while PPO self-play discovers long-horizon resource trade-offs that surpass imitation of human references.

\subsection{Computational Efficiency}
\label{sec:efficiency}

We evaluate environment simulation and online decision efficiency over five independent runs. Online latency is measured over 10,000 decisions on one CPU core; CardKS preprocessing includes residual arrangement search and candidate ranking, while complete decision latency additionally includes slot-to-action remapping and environment interface overhead ($\approx 0.002\text{--}0.07$ ms).

\begin{table}[tbp]
\centering
\small
\renewcommand{\arraystretch}{1.02}

\begin{tabular*}{0.88\textwidth}{@{\extracolsep{\fill}}lcccc@{}}
\toprule
\multicolumn{5}{@{}l}{\textit{Panel A: Simulation efficiency}} \\
\midrule
Environment & Legal (ms)$\downarrow$ & 1-Core DPS$\uparrow$ & 32-Env.\ DPS$\uparrow$ & Speedup$\uparrow$ \\
\midrule
\multicolumn{5}{@{}l}{\textit{GuanDan}} \\
DanZero Platform    & 0.0992          & 4,210.80           & 43,273.20           & 1.00$\times$ \\
\textbf{KSPlay}     & \textbf{0.0702} & \textbf{4,424.47}  & \textbf{56,638.51}  & \textbf{1.31$\times$} \\
\cmidrule(lr){1-5}
\multicolumn{5}{@{}l}{\textit{DouDizhu}} \\
DouZero Environment & 0.0171          & 8,687.97           & 127,042.90          & 1.00$\times$ \\
\textbf{KSPlay}     & \textbf{0.0066} & \textbf{15,644.31} & \textbf{267,242.16} & \textbf{2.10$\times$} \\
\cmidrule(lr){1-5}
\multicolumn{5}{@{}l}{\textit{Gin Rummy}} \\
RLCard Runtime      & 0.0103          & 40,261.28          & 536,786.13          & 1.00$\times$ \\
\textbf{KSPlay}     & \textbf{0.0002} & \textbf{45,300.87} & \textbf{704,994.15} & \textbf{1.31$\times$} \\
\bottomrule
\end{tabular*}

\vspace{0.55em}

\begin{tabular*}{0.88\textwidth}{@{\extracolsep{\fill}}lccc@{}}
\toprule
\multicolumn{4}{@{}l}{\textit{Panel B: Online decision efficiency}} \\
\midrule
Method & Preprocessing (ms)$\downarrow$ & Network (ms)$\downarrow$ & Complete Decision (ms)$\downarrow$ \\
\midrule
\multicolumn{4}{@{}l}{\textit{GuanDan}} \\
DanZero             & \textbf{0.6964}    & \underline{0.9008} & \textbf{1.5984} \\
DanZero+            & \underline{0.7716} & 1.2231             & \underline{1.9971} \\
\textbf{DanKS}      & 1.8161             & \textbf{0.3722}    & 2.2592 \\
\cmidrule(lr){1-4}
\multicolumn{4}{@{}l}{\textit{DouDizhu}} \\
DouZero             & \textbf{0.2926}    & \underline{0.9845} & \textbf{1.2790} \\
PerfectDou          & 1.9252             & 1.1768             & 3.3080 \\
\textbf{DouKS}      & \underline{1.2694} & \textbf{0.9572}    & \underline{2.2288} \\
\cmidrule(lr){1-4}
\multicolumn{4}{@{}l}{\textit{Gin Rummy}} \\
EAAI DNN Heuristic  & \underline{57.6606} & \underline{4.8977} & \underline{62.5583} \\
EAAI Dual Inception & 119.6296            & 12.8195            & 132.4491 \\
\textbf{RummyKS}    & \textbf{0.2667}     & \textbf{0.1941}    & \textbf{0.4619} \\
\bottomrule
\end{tabular*}

\caption{Efficiency comparison of KSPlay, CardKS, and reference methods. DPS denotes environment decisions per second, and speedup is measured against the 32-environment throughput of each reference environment. In Panel~B, the best and second-best values are shown in bold and underlined, respectively.}
\label{tab:ks-efficiency}
\end{table}

Table~\ref{tab:ks-efficiency} shows that KSPlay reduces legal-action generation time and improves 32-environment throughput by $1.31\times$, $2.10\times$, and $1.31\times$ in GuanDan, DouDizhu, and Gin Rummy, respectively. The largest gain appears in DouDizhu, where throughput rises from $127{,}042.90$ to $267{,}242.16$ DPS. CardKS achieves the lowest network latency across all three games, with total decision latency below $2.26$ ms. Despite the additional bounded DFS preprocessing in DanKS and DouKS, end-to-end execution remains practical for large-scale self-play and online evaluation. RummyKS requires only $0.4619$ ms per decision, approximately $135\times$ and $287\times$ faster than the two EAAI baselines.

\clearpage
\subsection{Emergent Strategic Behavior}
\label{sec:emergent-strategies}

\begin{figure}[ht!]
  \centering
  \includegraphics[width=0.66\textwidth]{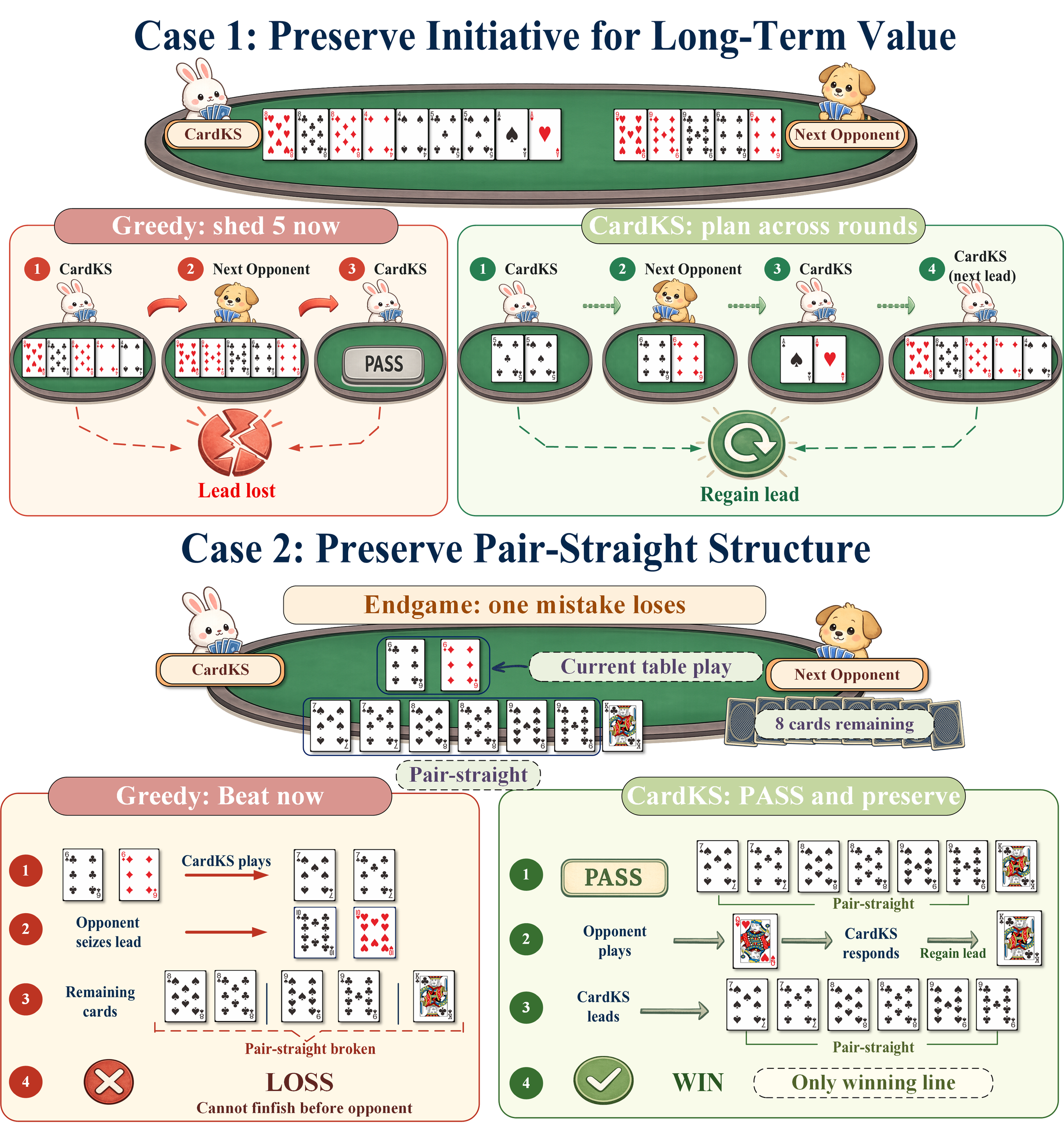}
  \caption{Representative non-greedy strategies emerging from self-play: CardKS preserves a high pair to regain initiative in Case~1 and passes to retain a winning pair straight in Case~2.}
  \label{fig:case-studies}
\end{figure}

Figure~\ref{fig:case-studies} contrasts emergent PPO self-play behaviors with greedy structural selection (\textbf{TopK-Top1}). In Case~1, whereas greedy ranking favors immediate card-count reduction, CardKS sacrifices short-term shedding to preserve a dominant high pair, which subsequently recaptures the lead and clears a larger combination. In Case~2, CardKS deliberately chooses \textsc{Pass} rather than breaking its $77\text{--}88\text{--}99$ consecutive-pair structure, preserving the sole winning continuation and supporting teammate tempo. Together with the $49.40$-point margin over TopK-Top1 in Table~\ref{tab:ablation-zh}, these cases confirm that exposing residual structural summaries over a Top-$K$ support enables PPO to master multi-turn initiative control, bomb/combo conservation, and cooperative timing.

\section{Conclusion}
\label{sec:conclusion-zh}

This work presents CardKS, a transferable structured decision framework for imperfect-information card games with large combinatorial action spaces. By evaluating post-action residual arrangements through a human-calibrated linear structural-value function with bounded DFS pruning, CardKS compresses vast legal action spaces into a compact Top-$K$ support and equips a candidate-conditioned PPO Actor--Critic with explicit structural summaries for long-horizon self-play. Supported by the KSCB human-expert benchmark and the high-throughput KSPlay simulation platform, experiments across GuanDan, DouDizhu, and Gin Rummy---along with orthogonal retrained ablations, pruned-state recall analyses, and Top-$K$ compute--performance studies---demonstrate that upstream structural retrieval and downstream structure-conditioned policy learning jointly drive strong, low-latency decision-making.

\beginappendix
\section{Additional Method Details}

CardKS constructs complete, non-overlapping arrangements (disjoint covers) of the visible post-action resources, evaluates them with a linear structural-value function, and maps the highest-value arrangement to a compact structural summary. This section specifies the bounded DFS pruning procedure, game-specific instantiations, and policy configuration.

\subsection{Bounded DFS Residual-Hand Arrangement Search}

Algorithm~\ref{alg:budgeted-search} expands at most $B$ search nodes by branching on the first uncovered physical resource $x\in U$ (eliminating group-order permutations). The always-feasible singleton cover $P_{\mathrm{atom}}$ is initialized outside the node budget $B$ to guarantee a valid fallback. During traversal, let $m$ denote the minimum group count discovered so far; branches exceeding the hand-count window $[m,m+n]$ or whose optimistic structural-value upper bound $\overline{V}_{\mathbf w_g}(U,P\mid\mathcal I_t,a)$---computed from minimum remaining group burden plus optimistic asset and control potential---cannot improve upon the best value $v^\star$ are pruned immediately.

\begin{algorithm}[htbp]
\caption{Bounded DFS Arrangement Search with Pruning}
\label{alg:budgeted-search}
\small
\begin{algorithmic}[1]
\Require \begin{minipage}[t]{\dimexpr\linewidth-5em\relax}Residual hand $\mathcal H'_{t,a}$, legal groups $\mathcal G_g$, context $(\mathcal I_t,a)$, budget $B$, hand-count window $n$\end{minipage}
\Ensure Searched arrangements $\widehat{\mathfrak P}^{B}_{t,a}$
\State $P_{\mathrm{atom}} \gets \mathrm{AtomicCover}(\mathcal H'_{t,a})$; $m \gets |P_{\mathrm{atom}}|$; $v^\star \gets V_{\mathbf w_g}(P_{\mathrm{atom}}\mid\mathcal I_t,a)$
\State $\mathcal F \gets \{(\mathcal H'_{t,a},\varnothing)\}$; $\mathcal P \gets \varnothing$; $\mathcal K \gets \varnothing$; $b\gets 0$
\While{$\mathcal F\neq\varnothing$ \textbf{and} $b<B$}
  \State $(U,P)\gets\mathrm{PopLIFO}(\mathcal F)$; $b\gets b+1$
  \If{$U=\varnothing$}
    \State $m \gets \min(m, |P|)$; $v^\star \gets \max(v^\star, V_{\mathbf w_g}(P\mid\mathcal I_t,a))$
    \State $\kappa\gets\mathrm{CanonicalSignature}_g(P)$
    \State If $\kappa\notin\mathcal K$, insert $P$ into $\mathcal P$ and $\kappa$ into $\mathcal K$
  \Else
    \State $lb \gets |P| + \mathrm{MinGroupsLB}_g(U)$
    \If{$lb \le m + n$ \textbf{and} $\overline{V}_{\mathbf w_g}(U,P\mid\mathcal I_t,a) > v^\star$}
      \State Select first uncovered physical resource $x\in U$
      \ForAll{$G\in\mathcal G_g$ such that $x\in G$ and $G\subseteq U$}
        \State Push $(U\setminus G, P\cup\{G\})$ onto $\mathcal F$
      \EndFor
    \EndIf
  \EndIf
\EndWhile
\State \Return $\widehat{\mathfrak P}^{B}_{t,a}\gets \{P_{\mathrm{atom}}\}\cup\mathcal P$
\end{algorithmic}
\end{algorithm}

\subsection{Game-Specific Components}

The three games instantiate legal card groups, linear structural-value terms, structural summaries, rule transitions, and PPO terminal rewards through a unified residual-structure interface (Table~\ref{tab:game-instantiations}).

\begin{table}[htbp]
\centering
\small
\renewcommand{\arraystretch}{1.15}
\setlength{\tabcolsep}{5pt}
\begin{tabularx}{\textwidth}{@{}>{\raggedright\arraybackslash}p{2.7cm}YYY@{}}
\toprule
Component & DanKS (GuanDan) & DouKS (DouDizhu) & RummyKS (Gin Rummy) \\
\midrule
Legal groups $\mathcal G_g$
& Singles, pairs, triples, full houses (triple--pair), straights, consecutive pairs, consecutive triples (steel plates), bombs, straight flushes, and four-joker rocket.
& Singles, pairs, triples, triple attachments, straights, consecutive pairs, airplanes with wings, four-card attachments, bombs, and two-joker rocket.
& Unmatched deadwood singles, same-rank sets, and same-suit consecutive runs. \\
\addlinespace[6pt]

Structural value $V_{\mathbf w_g}$ ($N_g, \mathbf A_g, \mathbf C_g$)
& $N_g$: residual group count $|P|$. $\mathbf A_g$: group-tier base value, rank strength, bomb size bonus, minus singleton fragmentation debt. $\mathbf C_g$: active-dimension initiative-retake potential, group-breaking penalty, trick control, lead progress, bomb/control spend, and \textsc{Pass}/escape pressure.
& $N_g$: residual group count $|P|$. $\mathbf A_g$: key-combination coverage, high-group rank strength, minus singleton/rank fragmentation. $\mathbf C_g$: initiative-retake potential, played-card expenditure, and public hand-count pressure by role.
& $N_g$: unmatched deadwood points and group burden. $\mathbf A_g$: run/set meld coverage and meld strength, minus isolated deadwood count. $\mathbf C_g$: discarded-card risk/value and terminal Gin/Knock completion bonuses. \\
\addlinespace[6pt]

Summary $\Phi_g$
& Composite score $r_{t,a}$, group count, decomposed asset/retake/break sub-scores, residual group-type histogram, hand/action sizes, level-card and action indicators.
& Composite score $r_{t,a}$, cover steps, key-group/card counts, high-group strength, fragments, residual group counts, hand/action sizes, public hand counts, phase and action indicators.
& Composite score $r_{t,a}$, deadwood points/cards, run/set counts and coverage, hand/discard values, and draw, discard, Knock, and Gin indicators. \\
\addlinespace[6pt]

Rule transitions $\mathcal T_g$
& \textsc{Pass} preserves $\mathcal H_t$; wildcard heart level-card substitutions, bombs, straight flushes, and four-joker moves follow deterministic two-deck rules.
& \textsc{Pass} preserves $\mathcal H_t$; physical-card conservation and suit-equivalent action effects are verified prior to canonicalization.
& \texttt{DrawStock} leaves the unrevealed draw hidden; \texttt{PickUpDiscard} adds the public card; \texttt{Discard}, \texttt{Knock}, and \texttt{Gin} remove a visible card. \\
\addlinespace[6pt]

PPO terminal reward $R_T$
& Zero-sum team finishing-order points in $\{\pm1,\pm2,\pm3\}$ (double-win $\pm3$, 1st--3rd $\pm2$, 1st--4th $\pm1$).
& Zero-sum win/loss outcome scaled by active bomb and rocket multipliers.
& Normalized RLCard terminal payoff difference incorporating deadwood margin, Gin bonus, Knock, and Undercut penalties. \\
\bottomrule
\end{tabularx}
\caption{Game-specific instantiations of the CardKS framework across GuanDan, DouDizhu, and Gin Rummy.}
\label{tab:game-instantiations}
\end{table}

All structural features are computed strictly from the acting player's visible resources and public history. The calibrated linear structural score $r_{t,a}$ orders the canonicalized Top-$K$ support, while the Actor and Critic consume each retained candidate action together with its structural summary $\mathbf z_{t,a}$.

\subsection{Network and PPO Configuration}

A candidate-conditioned Actor--Critic encodes the information state once and applies a shared candidate encoder to every valid action--summary pair. A masked softmax excludes padding positions, while the Critic aggregates valid candidate representations by a masked mean. Table~\ref{tab:network-config} summarizes the game dimensions and optimization constants.

\begin{table}[htbp]
\centering
\small
\renewcommand{\arraystretch}{1.12}
\setlength{\tabcolsep}{10pt}
\begin{tabular}{@{}lrrr@{}}
\toprule
Configuration & DanKS & DouKS & RummyKS \\
\midrule
State dimension          & 122     & 165     & 283 \\
Candidate dimension      & 117     & 89      & 90 \\
Candidate budget $K$     & 10      & 10      & 10 \\
Discount factor $\gamma$ & 0.99    & 0.99    & 0.99 \\
GAE parameter $\lambda$  & 0.95    & 0.95    & 0.95 \\
PPO clipping threshold   & 0.08    & 0.08    & 0.08 \\
Candidate masking        & softmax & softmax & softmax \\
Critic aggregation       & mean    & mean    & mean \\
\bottomrule
\end{tabular}
\caption{Network inputs and PPO configuration. Masking and mean aggregation operate only over valid candidate slots.}
\label{tab:network-config}
\end{table}

\FloatBarrier
\section{KS Card Benchmark}

KSCB contains source-derived, deidentified trajectories collected from an authorized commercial online platform. The public files preserve the complete ordered event sequence and terminal outcome of each retained trajectory. Decision counts below are the observed play and PASS events; legal-action sets are not stored in this release. Player identifiers are replaced by trajectory- or promotion-match-local aliases. Player profile, demographic, avatar, contact, social, and virtual-currency fields; company, product, billing, and platform-operation metadata; club/room/table identifiers; device, network, location, absolute-time, chat, media, and source-session counter fields are removed during preparation. Only game-mechanics settings needed to interpret the trajectory are retained from platform rule objects. GuanDan results retain finish-order indicators (\texttt{win\_index} and \texttt{win\_type}); DouDizhu results retain one \texttt{is\_winner} flag per game.

\subsection{Scale and Decision Distribution}

Table~\ref{tab:kscb-scale} reports the source-derived collection. The promotion-match and round statistics are overlapping views and must not be added together. The promotion-match view contains every deduplicated match for which all observed rounds are complete; the round statistics contain every completed deduplicated round.

\begin{table}[htbp]
\centering
\small
\renewcommand{\arraystretch}{1.12}
\setlength{\tabcolsep}{10pt}
\begin{tabular}{@{}lrrr@{}}
\toprule
Collection & Units & Decisions & D/unit \\
\midrule
GD complete promotion matches & 1,305  & 1,217,604 & 933.03 \\
GD completed rounds           & 14,878 & 1,222,259 & 82.15 \\
DDZ complete games            & 947    & 28,083    & 29.65 \\
\bottomrule
\end{tabular}
\caption{KSCB source-derived scale. Units are matches, rounds, and games, respectively; D/unit denotes decisions per unit. The promotion-match view contains 14,823 internal rounds.}
\label{tab:kscb-scale}
\end{table}

The decision distribution in Table~\ref{tab:decision-distribution} is computed directly from the completed-round GuanDan view and the complete-game DouDizhu view. GuanDan play/PASS decisions are event types 3/4; DouDizhu uses event types 9/10.

\begin{table}[htbp]
\centering
\small
\renewcommand{\arraystretch}{1.12}
\setlength{\tabcolsep}{12pt}
\begin{tabular}{@{}lrr@{}}
\toprule
Decision statistic & GuanDan & DouDizhu \\
\midrule
Play  & 551,908 (45.15\%) & 14,799 (52.70\%) \\
PASS  & 670,351 (54.85\%) & 13,284 (47.30\%) \\
Total & 1,222,259         & 28,083 \\
\bottomrule
\end{tabular}
\caption{Observed play and PASS decision distribution.}
\label{tab:decision-distribution}
\end{table}

\subsection{Trajectory Preparation and Quality Validation}

The GuanDan exports contain 15,258 round records. Record normalization yields 14,896 unique rounds and 1,323 promotion-match identifiers. Completion checks identify 14,878 finished rounds. Requiring every observed round in a match to be complete yields 1,305 promotion matches containing 14,823 rounds. The DouDizhu exports contain 4,989 records, of which 947 have exactly three players and a terminal result.

\begin{table}[htbp]
\centering
\small
\renewcommand{\arraystretch}{1.12}
\setlength{\tabcolsep}{12pt}
\begin{tabular}{@{}lrr@{}}
\toprule
Processing stage & GuanDan & DouDizhu \\
\midrule
Raw records                & 15,258 & 4,989 \\
Deduplicated records       & 14,896 & --    \\
Complete trajectories      & 14,878 & 947   \\
Complete promotion matches & 1,305  & --    \\
\bottomrule
\end{tabular}
\caption{Source-derived trajectory preparation counts.}
\label{tab:data-flow}
\end{table}

The release validator checks nonempty ordered event sequences, player counts, terminal results, release-local identifiers, and retained-field structure. A separate full-file audit checks source identifiers, removed fields, nested JSON, free-text and contact patterns, compressed and uncompressed hashes, decision counts, and winner indicators. All released trajectories pass these checks. The completed GuanDan rounds are therefore completion-qualified; they are not labeled as rule-engine replay-valid because legal-action reconstruction is not part of this release audit.

\FloatBarrier
\section{KSPlay Parallel Scaling}

\begin{figure}[htbp]
\centering
\includegraphics[height=0.44\textheight,keepaspectratio]{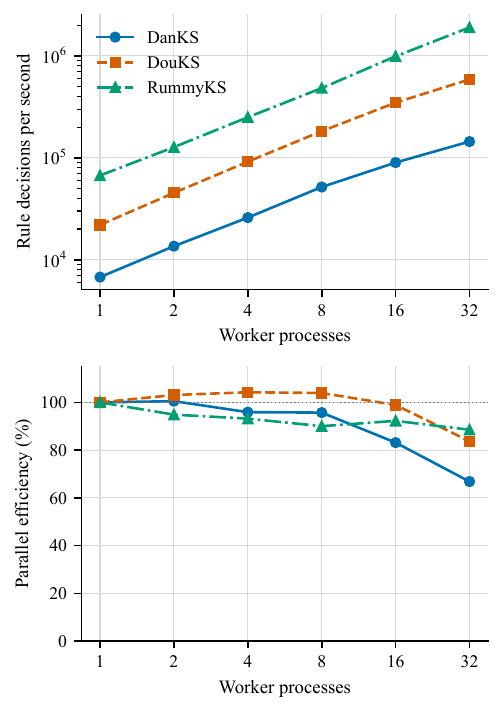}
\caption{KSPlay rules-environment scaling. The upper panel reports native rule decisions per second; the lower panel reports speedup divided by worker count. Each curve is normalized within its game because the counted transition follows that game's rule interface.}
\label{fig:ksplay-scaling}
\end{figure}

We measure KSPlay rules-environment throughput with 1, 2, 4, 8, 16, and 32 worker processes on a 96-core CPU server. Every worker level is repeated five times, and Figure~\ref{fig:ksplay-scaling} reports the median. The measured region includes rule transitions, legal-action generation, and process coordination; policy-network inference is outside this rules-engine benchmark. Table~\ref{tab:ksplay-setting} gives each game's fixed workload.

\begin{table}[htbp]
\centering
\small
\renewcommand{\arraystretch}{1.12}
\setlength{\tabcolsep}{10pt}
\begin{tabular}{@{}lll@{}}
\toprule
Game & Measured workload & Scaling load \\
\midrule
DanKS   & 32,768 played-card decisions                      & Fixed total \\
DouKS   & 4,096 games; 249,856 rule decisions               & Fixed total \\
RummyKS & 100,000 measured and 3,000 warm-up steps per worker & Fixed per worker \\
\bottomrule
\end{tabular}
\caption{KSPlay process-scaling workloads.}
\label{tab:ksplay-setting}
\end{table}

At 32 workers, DanKS, DouKS, and RummyKS reach $21.39\times$, $26.79\times$, and $28.33\times$ their single-worker throughput, with parallel efficiencies of 66.83\%, 83.70\%, and 88.54\%. The fixed-total-load curves show the increasing effect of process coordination at high concurrency, whereas the fixed-per-worker RummyKS workload maintains high utilization. This analysis studies scaling within KSPlay as worker count increases; the environment-efficiency experiment compares KSPlay with public reference environments at a common 32-environment operating point.

\FloatBarrier
\section{Additional Experimental Analyses}

\subsection{Stage- and Mode-Stratified Action-Space Statistics}

Table~\ref{tab:stage-mode-actions} details legal-action distributions across early ($>\!2/3$ initial cards), mid ($1/3\text{--}2/3$), and late ($\le\!1/3$) game stages stratified by active \emph{lead} versus \emph{follow} turns. While constrained following turns (especially in late stages, where over $65\%$ of turns admit only a single legal move) pull overall medians down to single digits, lead decisions exhibit massive combinatorial branching, underscoring the necessity of structured Top-$K$ candidate retrieval.

\begin{table}[htbp]
\centering
\small
\renewcommand{\arraystretch}{1.12}
\setlength{\tabcolsep}{7pt}
\begin{tabular}{@{}l r@{ / }l r@{ / }l r@{ / }l r@{ / }l@{}}
\toprule
Stage & \multicolumn{2}{c}{\makecell{GD Lead\\(17.05\%)}} & \multicolumn{2}{c}{\makecell{GD Follow\\(82.95\%)}} & \multicolumn{2}{c}{\makecell{DDZ Lead\\(22.80\%)}} & \multicolumn{2}{c@{}}{\makecell{DDZ Follow\\(77.20\%)}} \\
\midrule
Early (median / P95) & 245 & 1,093 & 7 & 97 & 41 & 124 & 2 & 10 \\
Mid (median / P95)   &  48 & 171   & 2 & 17 & 13 & 33  & 2 & 6  \\
Late (median / P95)  &   7 & 23    & 1 & 5  &  3 & 8   & 1 & 3  \\
\bottomrule
\end{tabular}
\caption{Median and 95th-percentile legal-action counts stratified by game stage and play mode (lead vs.\ follow) in GuanDan (GD) and DouDizhu (DDZ).}
\label{tab:stage-mode-actions}
\end{table}

\subsection{Conditional Recall on States Requiring Top-10 Pruning}

In addition to the $|\mathcal A_t|>20$ high-branching subset reported in the main text, Table~\ref{tab:recall-gt10} evaluates conditional expert recall over all states strictly requiring Top-10 pruning ($|\mathcal A_t|>10$), using a fixed common decision denominator across $K\in\{1,3,5,8,10\}$ and $10{,}000$-replicate trajectory-clustered bootstrap 95\% confidence intervals.

\begin{table}[htbp]
\centering
\small
\renewcommand{\arraystretch}{1.12}
\setlength{\tabcolsep}{9pt}
\begin{tabular}{@{}lrrrrr@{}}
\toprule
Game ($|\mathcal A_t|>10$) & R@1 & R@3 & R@5 & R@8 & R@10 \\
\midrule
DanKS ($8{,}845$)    & 43.43\% & 66.12\% & 79.16\% & 87.12\% & 90.16\% \\
DouKS ($4{,}649$)    & 30.52\% & 55.04\% & 69.26\% & 81.48\% & 86.04\% \\
RummyKS ($11{,}884$) & 29.93\% & 68.07\% & 86.03\% & 96.48\% & 98.62\% \\
\bottomrule
\end{tabular}
\caption{Conditional expert-action recall across states strictly requiring Top-10 pruning ($|\mathcal A_t|>10$) with unified per-game denominators.}
\label{tab:recall-gt10}
\end{table}

\subsection{Evaluation Sampling Stability Across Match Budgets}

Table~\ref{tab:eval-variability} reports central 95\% paired-board bootstrap intervals and estimator variances ($\text{pp}^2$) for DanKS, DouKS, and RummyKS against their respective rule-based baselines across evaluation scales from $100$ to $5{,}000$ games/matches. At $1{,}000\text{--}5{,}000$ paired games, estimator variance drops to $\le 2.02\,\text{pp}^2$ ($\le 0.40\,\text{pp}^2$ at $5{,}000$), providing tight uncertainty bounds at practical evaluation cost.

\begin{table}[htbp]
\centering
\small
\renewcommand{\arraystretch}{1.12}
\setlength{\tabcolsep}{10pt}
\begin{tabular}{@{}lrrr@{}}
\toprule
Game \& Budget & 95\% Win-Rate Interval & Variance ($\text{pp}^2$) & Std.\ Dev.\ (pp) \\
\midrule
DanKS ($100$)     & 57.00\%--74.00\% & 20.21 & 4.50 \\
DanKS ($500$)     & 61.80\%--69.80\% &  4.04 & 2.01 \\
DanKS ($1{,}000$) & 63.00\%--68.60\% &  2.02 & 1.42 \\
DanKS ($5{,}000$) & 64.56\%--67.04\% &  0.40 & 0.64 \\
\midrule
DouKS ($100$)     & 80.00\%--93.00\% &  9.98 & 3.16 \\
DouKS ($500$)     & 84.00\%--89.60\% &  2.00 & 1.41 \\
DouKS ($1{,}000$) & 84.90\%--88.80\% &  1.00 & 1.00 \\
DouKS ($5{,}000$) & 86.02\%--87.76\% &  0.20 & 0.45 \\
\midrule
RummyKS ($100$)     & 66.00\%--82.00\% & 16.81 & 4.10 \\
RummyKS ($500$)     & 70.80\%--78.00\% &  3.36 & 1.83 \\
RummyKS ($1{,}000$) & 71.90\%--77.00\% &  1.68 & 1.30 \\
RummyKS ($5{,}000$) & 73.36\%--75.62\% &  0.34 & 0.58 \\
\bottomrule
\end{tabular}
\caption{Paired-board bootstrap 95\% win-rate intervals and estimator variances against rule-based baselines across evaluation budgets.}
\label{tab:eval-variability}
\end{table}

\FloatBarrier
\section{Code and Data Availability}

The unified multi-game CardKS framework---covering residual-arrangement search, candidate ranking, candidate-conditioned Actor--Critic, PPO self-play, KSPlay rules-as-code environments, and the public KSCB benchmark (\texttt{guandan\_matches.jsonl.gz} and \texttt{doudizhu\_games.jsonl.gz}, covering 1,305 source-derived GuanDan promotion matches / 14,823 internal rounds and 947 complete DouDizhu games under CC BY-NC 4.0)---is publicly available at \url{https://github.com/Calix-L/CardKS}. The dedicated GuanDan competitive agent and training/evaluation codebase (DanKS) are publicly available at \url{https://github.com/Calix-L/DanKS}.

\end{document}